\documentclass[letterpaper, 10 pt, conference]{ieeeconf} 

\usepackage{times}
\usepackage{comment}
\usepackage{graphicx} 
\usepackage{xcolor}
\usepackage{amsmath}
\usepackage{graphbox}

\IEEEoverridecommandlockouts                              

\title{\LARGE \bf
Robots with more complex foot shapes jump higher on granular media
}

\author{Nathaniel Newcomer$^{1}$, Srushti Raste$^{1}$, Alan Zhang$^{1}$, Tonia Hsieh$^{2}$, and Sonia Roberts$^{1,\dagger}$
\thanks{$^{1}$Mathematics and Computer Science, Wesleyan University}%
\thanks{$^{2}$Department of Biology, Temple University}%
\thanks{$^{\dagger}$ {\tt\small sfroberts@wesleyan.edu}}
}

\begin{document}

\maketitle
\thispagestyle{empty}
\pagestyle{empty}

\begin{abstract}

Recent advances have significantly improved the reach of robots into humans' daily life. %
However, robot locomotion on soft, unstructured environments remains a challenge. %
Increasing the surface area of a robot's feet is known to improve locomotion performance on soft ground, but the effect of complex foot morphologies has yet to be explored. %
We tested five morphological families of feet: Radially symmetric feet with toes, inspired by sand specialist lizards; fractal feet, inspired by root structures; grid feet, inspired by snow shoes; and a square zig-zag shape and a slit foot composed of horizontal bars surrounded by a square, both inspired by potato mashers. %
We demonstrated a significant increase in jump height for a robot using complex feet compared with a round foot with the same surface area, with up to a 70\% increase for a foot with toes. We used discrete element model simulations to investigate underlying mechanisms for this increase in performance at the level of grain-grain interactions. %
Feet with higher complexity interacted with a larger number of grains, increasing the size of the stagnant zone under the foot as it intruded into the granular media. %
We present a simple heuristic based on the foot outline which can be used in place of a discrete element model simulation to estimate the effective surface area of a foot. %
\end{abstract}


\section{Introduction}

\subsection{Background and motivation}

It is becoming ever more possible to offload dull, dirty, and dangerous work from humans to machines, but robot locomotion is still unreliable in natural, unstructured, and soft environments \cite{chen2025dynamic, torres2022legged}. %
Much current progress is focused around data-driven methods for control \cite{ha2025learning}. %
However, for many kinds of interaction between a robot and its environment, the physical shape and structure of the robot's end effectors can make a huge difference in performance \cite{xie2024strong, qian2015principles,  brown2010universal}. %
Locomotion on granular media is one particularly good example of this phenomenon. %

Granular media is ubiquitous in the natural environment (e.g., sand \cite{aguilar2016robophysical}, dirt \cite{perez2016assessing}, and snow \cite{d2000mechanical}). %
A granular medium exerts three forces in response to intrusion \cite{feng2019support, kang2018archimedes, behringer2018physics, aguilar2016robophysical, li2013terradynamics, jaeger1996physics}: A hydrostatic force related to the depth and surface area of the intruder, a hydrodynamic force related to its velocity, and an added mass term related to its acceleration. %
Precisely modeling granular media is nontrivial \cite{kang2018archimedes, aguilar2016robophysical, li2013terradynamics} because the forces are nonlinear and can strongly depend on grain-level characteristics (e.g., friction, size, and density \cite{li2013terradynamics}), bulk characteristics like the compaction of the media \cite{jaeger1996physics, behringer2018physics}, characteristics of the interaction such as angle of intrusion \cite{li2013terradynamics} and incline \cite{han2019dynamic}, and dynamic characteristics such as the speed and acceleration of an intruding object in addition to depth \cite{aguilar2016robophysical}. %
Developing robot mechanisms and behaviors for granular media is further complicated because the ground itself must be modeled as an independent variable \cite{li2012multi, qian2015principles, aguilar2016review, roberts2019mitigating}. %

Evolution can provide hints for potential robot designs, supplying examples of complex structures interacting effectively with granular media. %
For example, lizards are found in almost every type of environment and on almost every major landmass. %
Lizards' foot morphologies vary greatly by species, but sand specialist lizards --- which can reach speeds of 10 body lengths per second on sand \cite{li2012multi} --- often have long, thin toes. %
Similarly, fractal root structures can anchor very effectively into granular media, with strong forces required to pull plants out \cite{dyson2014pull}. %

However, thus far, roboticists have tended to use only feet with relatively simple shapes like discs or rectangular prisms \cite{aguilar2016robophysical, qian2015principles, roberts2021virtual}. %
The interactions between these shapes and granular media can be well modeled \cite{kang2018archimedes}, and can reveal important fundamental principles central to soft matter physics \cite{aguilar2016robophysical}. %
But with recent technological and computational advances, it is now possible to address morphological complexity in these interactions, with biological inspiration providing a powerful roadmap. %
We used a combination of discrete element model simulations and physical experiments with a jumping robot to compare jumps using complex, biologically inspired feet with traditional simple feet. 

\subsection{Contributions}
\begin{itemize}
    \item Physical experiments in which a robot jumped higher on granular media with complex feet
    \item Discrete element model simulations of five families of feet with complex outlines intruding into granular media
    \item A description of the mechanism of action by which complex foot shapes increase force response from granular media, i.e., by increasing the number of grains moving with the foot through the media 
    \item A heuristic based on the particle size and foot outline which can be used to estimate locomotion performance on granular media relative to the performance of a foot with a simple shape and equivalent surface area 
\end{itemize}

\section{Methods for physical experiments}

\subsection{Foot designs}
\label{sec:methods_foot_shape}

We used custom Python script plug-ins for Autodesk Fusion 360 to programmatically generate five families of foot shapes as STL files, controlling surface area with a constraint (Fig. \ref{fig:feet_robot_kinematics}). %
We checked the surface area by summing a binary mask defined by the outline of the foot and found that no experimental feet varied in surface area by more than 2\%. %
Feet were printed from PLA with a Bambu X1 Carbon 3D printer at 100\% infill. %
The control foot and toe family weighed 85 g, fractal family weighed 81 g, and the zig-zag, grid, and slit families were 79 g. %

\subsubsection{Feet with toes}
\label{sec:methods_foot_toes}

These feet were inspired by the long, thin toes of sand specialist lizards. %
For a given number of toes $N$, toe length $L_t$ (1/4 total diameter), and surface area $A$, the plug-in generated 400 sample points in Cartesian coordinates along the outside perimeter of the foot, defined by $x(\theta) = r(\theta) \cos(\theta)$ and $y(\theta) = r(\theta) \sin(\theta)$ where $r(\theta) = \sqrt{A \pi^{-1} - L_t^2  2^{-1}} + L_t \sin(N \theta)$ and then fit a curve using spline interpolation. %
The 20- and 30-toed feet, which had extremely high curvature points, were then remeshed. 

\subsubsection{Fractal feet}
The fractal feet were inspired by root structures. %
We started with a cross made from overlapping 20 x 5 mm rectangles. %
To increase the fractal depth, we replaced the ends of each rectangle with a cross scaled down by 0.5. %

\subsubsection{Grid feet}

These feet were inspired by snow shoes. %
We started with a square foot with 31.03 mm sides and a grid of 8x8 holes that were each 2 mm x 2 mm (based on the particle diameter of the simulated poppy seeds, see Table \ref{tab:simulated_granular_media}). %
We progressively combined the holes to make the 4x4, 3x3, and 2x2 feet. %
For a number of holes $N$, we divided the area that we needed to subtract from the total surface area by $N$ and then evenly distributed those holes through the foot. %


\subsubsection{Zig-zag feet} 
The last two families were inspired by potato mashers, filling out the morphological design space to test the relationship between gaps in the foot and locomotion performance. %
Each foot has $N = 5$ parallel straight legs of length $H$ and width $w$, joined at alternating ends by short connectors of length $g$ and width $w$ to form a continuous serpentine strip. %
For a target surface area $A$, the ribbon's planar area is its width times its total unfolded length, $A = w  \left(N  H + (N-1)\,g\right)$, giving $H = (A/w - (N-1)\,g) / N$. Solving for $H$ guarantees every zig-zag foot matches the total surface area of the reference round foot.

\subsubsection{Slit feet} 

The slit feet were generated using the same basic procedure as the zig-zag feet, except that we fixed $w$ and varied $g$. %
We then enclosed the foot in a square and adjusted $w$ to maintain the surface area. %

\subsubsection{Control round feet}
We included round feet with radii 45, 52.5, 60, and 67.5 mm as controls. 

\begin{figure}
    \centering
    \vspace{3mm}\includegraphics[height=0.55\columnwidth,angle=90]{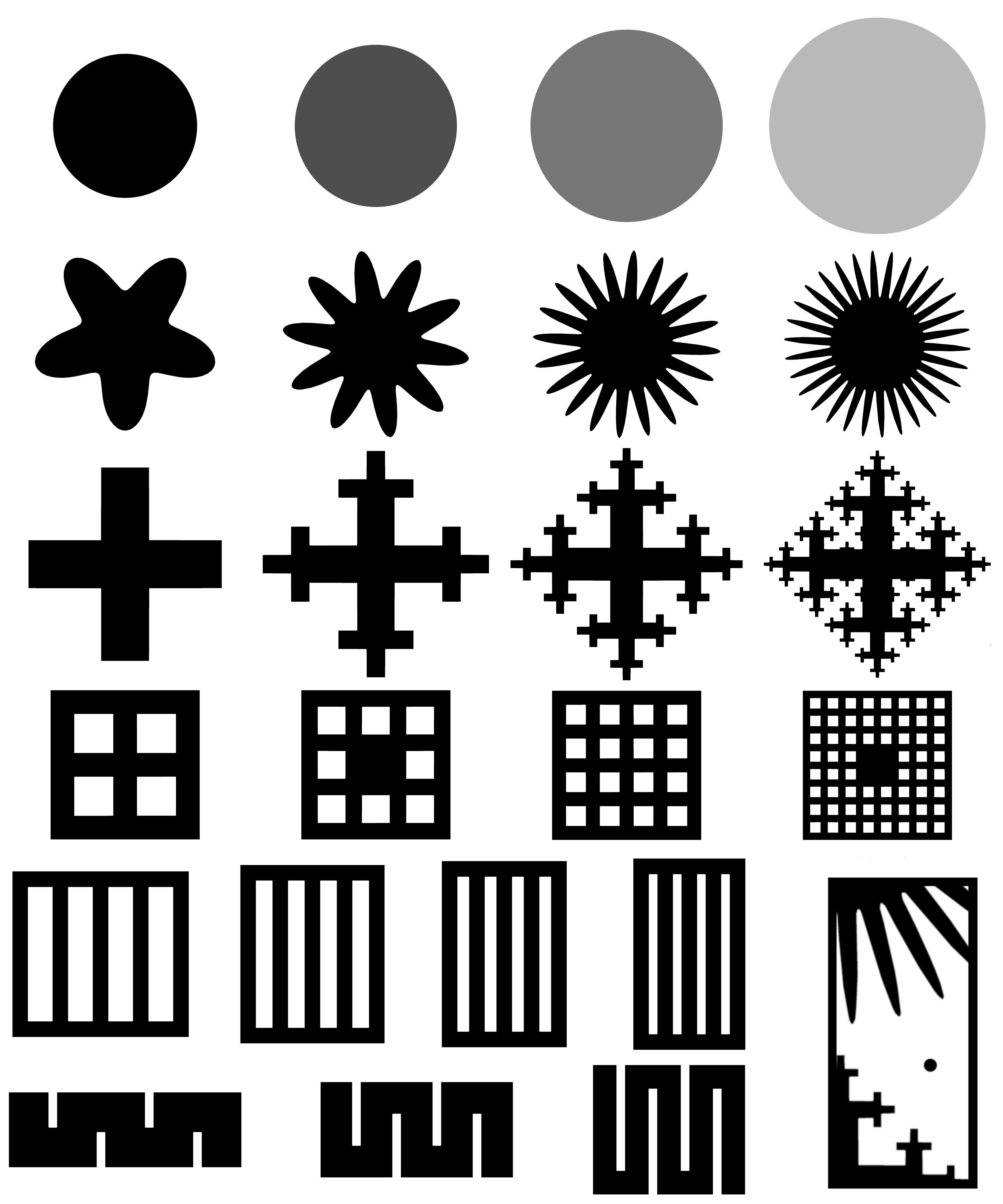}
    \vspace{3mm}
    \includegraphics[height=110px]{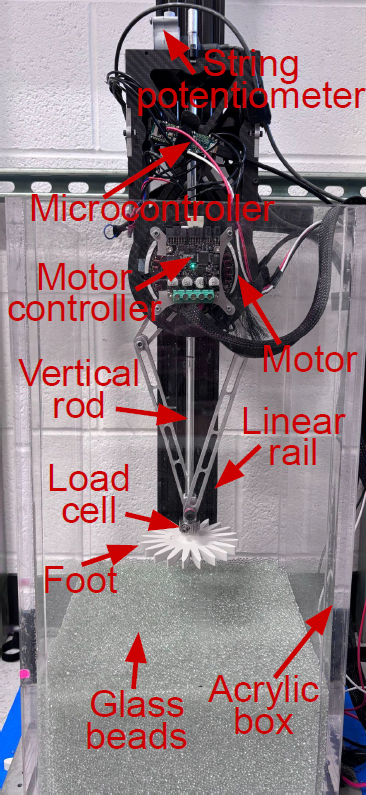}
    \raisebox{0.5cm}{\includegraphics[height=80px]{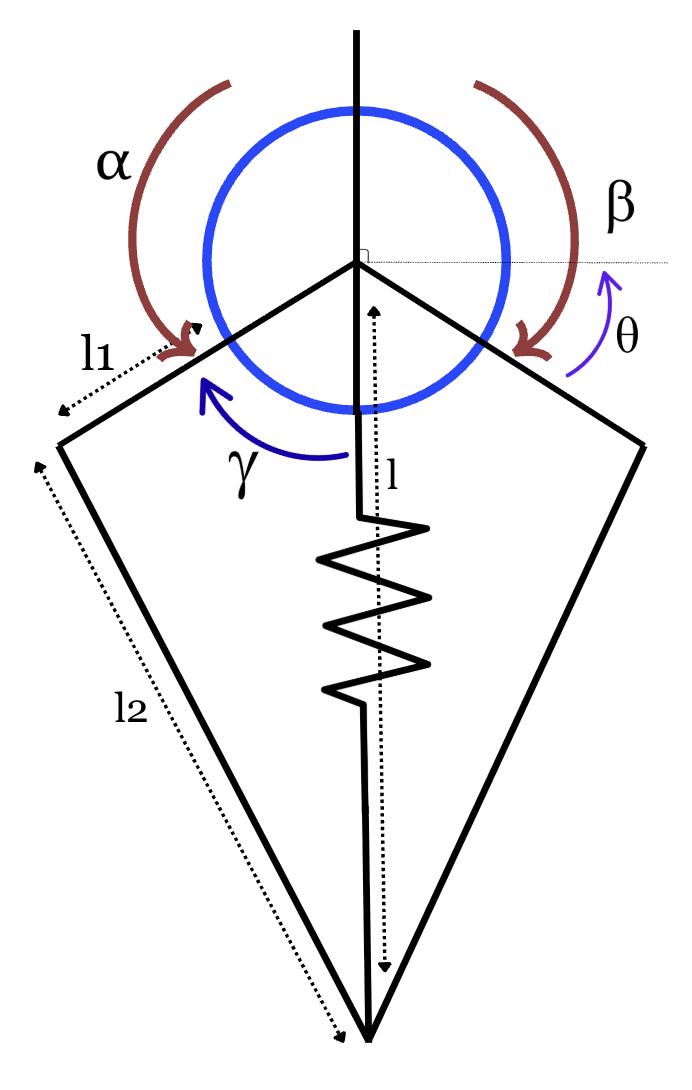}}
    \caption{(Left) Feet tested on the robot. All experimental feet have the same surface area as the smallest round foot (black). From left, the morphological families are: Round (control), toes, fractal, grid, slit, and zig-zag. The inset shows the relative size of one glass bead. (Middle) Labeled picture of the robot. (Right) The kinematics for the robot. }
    \label{fig:feet_robot_kinematics}
\end{figure}


\subsection{Jumping robot experiments}
\label{sec:methods_physical}

We jumped a physical one-legged robot in a controlled granular media bed (Fig. \ref{fig:feet_robot_kinematics}) with feet from all five morphological families and a set of round control feet. %

\subsubsection{Robot hardware}
\label{sec:methods_physical_robot_hardware}

The robot (Fig. \ref{fig:feet_robot_kinematics}) uses two opposing direct-drive motors based on the symmetric five-bar linkage from \cite{kenneally2016design}. %
Each motor is attached to a short (0.1 m) link $L_1$, which can freely rotate relative to a second, longer (0.2 m) link $L_2$. 
The two ends of the second, longer link attach at the ``ankle'' of the robot. %
A vertical rod passes through a linear bearing in the top of the chassis and attaches to the ankle, which linearizes the motion of the foot. %


Let $\gamma$ be the angle between the vertical rod and $L_1$ in radians, and $L$ the linear length of the robot leg from the foot to the center of mass. %
Then $\gamma = \cos^{-1}((L^2+L_1^2-L_2^2)\cdot(2\cdot L_1 \cdot L)^{-1})$. 
Let $\alpha = - (\theta_{0} \cdot 2 \cdot \pi) + {\frac{\pi}{2}}$ and $\beta =  (\theta_{1} \cdot 2 \cdot \pi) - {\frac{\pi}{2}}$. Then we can define the relations between $\gamma$ and motor angles $\theta_0, \theta_1$ and the leg length $L$ as $\gamma = {(\alpha + \beta) \cdot 2^{-1}}$ and $L = L_1 \cdot \cos(\gamma) + \sqrt{L_2^2 - L_1^2 + L_1^2 \cdot \cos^2(\gamma)}$. 


The motor mount and the leg links were waterjet cut from aluminum MIC 6. %
The vertical rod, leg links from both the motors, and the load cell were attached using a CNC milled aluminum part. %
A heat-set threaded insert connected the feet to the threaded end of the vertical rod. %

The robot was attached to a gantry plate which could move freely along a vertical linear rail bolted to the wall. 
The vertical rail extended down into the granular media box (Sec. \ref{sec:methods_physical_media}). %
The string potentiometer (Sec. \ref{sec:methods_physical_instrumentation}) provided a constant upward force, slightly reducing the weight of the robot. %
The total weight of the robot was 1.5 kg. %

\subsubsection{Robot electronics}
\label{sec:methods_robot_electronics}
We used two Tmotor U8 Lite L 110 KV BLDC motors, two ODrive Pro controllers, two AS5047D magnetic rotary encoders, and one Teensy 4.1 microcontroller. %
The ODrive Pro communicates with the AS5047D Encoder via the SPI protocol. All the calibration steps including the motor and encoder calibration were done using ODrive Web GUI. The torque limit of each motor was set to 1.8 Nm. %
The encoder magnet is attached to the motor's back shaft and the IC is mounted with a custom 3D printed PLA fixture.
The Teensy runs the main closed loop control code, sending gain switching commands to the ODrives via the UART protocol at 1 MHz. %
The robot was powered using a Thunderpower 4-cell 6400 mAh LiPo battery. 

\subsubsection{Instrumentation}
\label{sec:methods_physical_instrumentation}

The robot’s jump height was measured using a SP2-50 string potentiometer mounted to the top of the robot and attached to a 3D printed fixture on the top of the rail. %
The current draw was recorded using a Pololu ACS37220LEZATR-150B3 bidirectional current sensor placed between the motors and the battery. 
A Teensy 4.1 microcontroller captured data and transmitted it to a Python script via serial over USB communication at a sample rate of 1.6 kHz. %
The Teensy received power through a separate line than the motors. %

We collected force data at the robot's ankle using a FUTEK LCM 300 miniature threaded in line load cell. %
The fixed threaded end of the load cell was inserted to the aluminum mount holding the legs and the rod. %
The active threaded end of the load cell was attached to the foot using a heat-set threaded insert. %
The loadcell was connected to a FUTEK USB 225 Pro Amplifier, which was connected to the same computer as the Teensy. %
We collected data using FUTEK's device communication Python library at 2.4 kHz, filtered with a moving average window of size 3. %

\subsubsection{Robot jumping control}
\label{sec:methods_physical_robot_control}

The robot uses SLIP model control (Spring-Loaded Inverted Pendulum) \cite{full1999templates}. 
The motors work in parallel to emulate a torsional spring, which switches between soft and stiff modes. %
The rest length of the spring never changes, meaning that the programmed position of the robot's motors is the same regardless of mode. %
During soft mode, the proportional and derivative gains are low, and the leg compresses under the weight of the body. %
When the leg stops compressing, i.e., the velocity of the motors goes to zero or the motor positions exceed a pre-defined angle of 0.28 revolutions (15 cm leg length), the robot leg switches to the stiff mode. %
The sudden change to higher gains injects spring potential energy, causing the leg to rapidly expand and the robot to jump. %
When the leg reaches its neutral position, it switches to the soft mode. %
 
The ODrive uses a nested velocity-based control loop with pos\_gain (1/s) and vel\_gain ((Nm s)/turns) which can be mapped to a PD control loop. %
Kp is pos\_gain $\times$ vel\_gain and Kd is vel\_gain. %
Our gains were pos\_gain = 25 Nm/turns, vel\_gain = 0.7 (Nm s)/turns in the soft mode and pos\_gain = 110 Nm/turns, vel\_gain = 1.2 (Nm s)/turns in the stiff mode. %

\subsubsection{Controlled granular media bed}
\label{sec:methods_physical_media}

We used a clear acrylic box (Fig. \ref{fig:feet_robot_kinematics}) with a 0.3 x 0.3 m base and 0.6 m walls filled to a depth of 0.16 m with 3.4 mm diameter glass beads (Jaygo, Inc., 7 Emery Ave, Randolph, NJ, 07869). %
Before each jump, the beads were stirred and smoothed. %
The experimenter mixed the media vertically and in a circle to break up jammed regions and build a small mound in the center of the box. %
The media was smoothed by moving a slider back and forth across the surface of the granular media 8 times (4 forward, 4 back). %
The slider extended from the top of the acrylic bed to the surface of the media, with wings that hooked over the edges of the box to ensure that the height of the media was the same for each experiment. %
This granular media was demonstrated in \cite{roberts2021virtual} to only have a possible range of packing fractions between 0.61 and 0.63, which produces a negligible difference in the force response due to a jump from a robot of this size \cite{aguilar2016robophysical}. %

\subsubsection{Experimental protocol}
\label{sec:methods_physical_protocol}



\begin{figure*}[ht!]
\vspace{3mm}\includegraphics[width=\textwidth]{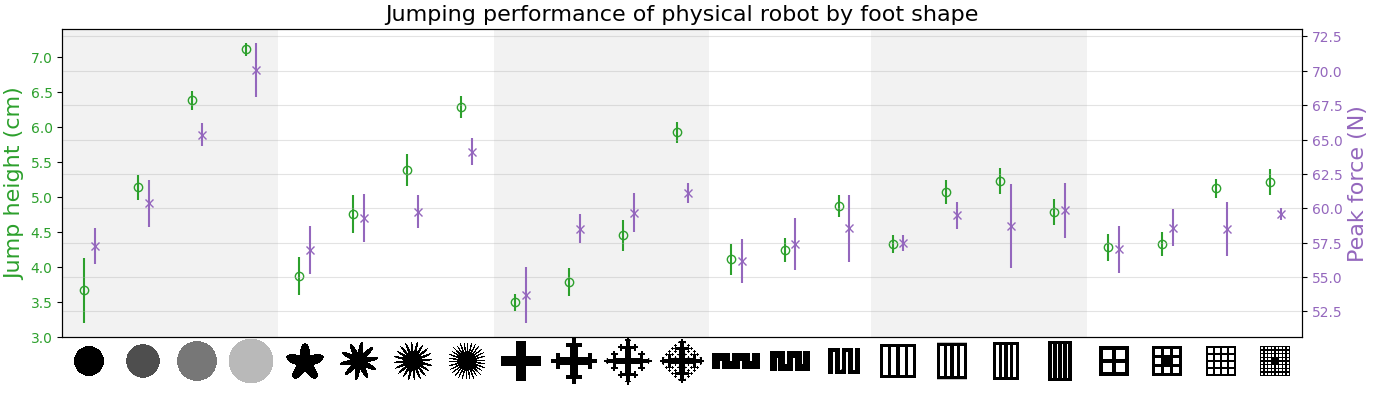}
  \caption{Means and one standard deviation of the jump height of the one-legged robot (green) and peak forces during the jump (purple) by foot shape. All black feet have the same surface area as the smallest round foot. }
  \label{fig:physicaljumps}
\end{figure*}

The control code (Sec. \ref{sec:methods_physical_robot_control}) was the same in every experiment. %
In each experiment, we first charged the 4-cell LiPo battery to 15.73 V, checking that each cell was balanced between 3.915 and 3.95 V with a Cellmeter Balance checker, and lubricated the vertical rod with Ballistol Multi-Purpose Oil. %
The battery was connected directly to the motor controllers, with the microcontroller receiving power from the data logging computer. %
We mixed the granular media as specified in Sec. \ref{sec:methods_physical_media} before each jump. %
For each jump, we aligned the robot to the drop height mark on the rail, dropped the robot, and caught it after two jumps to ensure that the first jump was fully captured. %
Across all experiments, the average and standard deviation of the height of the robot's center of mass at the time it was dropped were 50.93 cm and 0.0473 cm, with the foot 3.43 cm above the surface. %
The average and standard deviation of the velocity at the midpoint of the descent were 55.3 cm/s and 2.63 cm/s (position data despiked with a Hampel filter, then smoothed with a 20 Hz Butterworth filter, and a velocity was fit over 40 ms). %

\subsection{Fixed velocity intrusion experiments}

\subsubsection{Glass bead intrusions}

We used an Ametek Chatillon CS225 Series materials test system to intrude all feet jumped on the robot into a smaller bed (0.347 x 0.23, 0.16 m depth) with the same 3.4 mm glass beads used for jumping experiments and prepared using the same procedure (stirred and smoothed with a slider before every intrusion). %
Feet were intruded up to 5 cm of depth at a rate of 100 mm/min (= 0.00167 m/s), with force and displacement captured at 1 kHz. %
We collected 5 intrusions per foot. %


\subsubsection{Poppy seed intrusions}

We performed 1.12 $\pm$ 0.01 m/s (N = 51 trials) intrusions into a 10.2 cm deep poppy seed substrate (diameter 1.3 +/- 0.2 mm; n = 652 seeds) in a 41.9 x 20.3 x 25.4 cm (LxWxH) acrylic box. %
Feet were mounted on a custom 3D printed bracket mounted on a rail (Heecho high-speed belt drive linear guide rail; distributed by Amazon) and driven by a brushless servo motor (NEMA 23 ClearPath-MCPV; Teknic, Inc., Victor, NY). 
The mount required a large central solid regions so we were only able to test the round, fractal, and toe families. %
We resized the feet so that the relative size of a grain would be consistent between intrusions into poppy seeds and glass beads. %

At the start of each trial, the entire volume was thoroughly mixed by hand to loosen any compacted material and then leveled with a custom-built screed supported by rails, ensuring consistent material height between trials. A minimum of five trials were recorded for each model with a final range of n = 4-7 trials per model suitable for analysis. 

Each trial was recorded in lateral view using a high-speed camera (Photron SA-3; Photron USA, San Diego, CA) recording at 500 fps using a 1/1500 s shutter. %
Videos were calibrated with a ruler mounted beside the intruder rail, with pixel to centimeter conversion calculated using Fiji \cite{schindelin2012fiji}. %
Intruder position was digitized using DLTdv8a \cite{hedrick2008software}. 
Vertical position of the Z-axis was verified using a plumb line. %

Forces were measured using an ATI Mini-40 6 d.o.f. force/torque sensor (ATI Industrial automation, Apex, NC) and filtered using a 4th order 30 Hz low-pass Butterworth filter. %
Force data were synchronized with each video by tapping the intruder in the field of view following each intrusion so that the moment of contact was recorded on video and on the force trace. %
Intrusions were controlled and data were analyzed using custom code in MATLAB 2025b. %

\section{Results from physical experiments}

In Fig. \ref{fig:physicaljumps} we show the shape of each foot tested and the jump height (green). %
All feet with the same shade have the same surface area, with black feet equivalently sized to the 45 mm radius round foot. %
There were significant differences between the jump heights of the round control foot and all experimental feet except for the 5-toed foot and the fractal feet with depths 0 and 1 (one-way ANOVA, post-hoc Tukey test, p $<$ 0.001). %
In the feet with toes and the fractal feet, higher complexity feet are associated with higher jump heights (all feet with toes are significantly different from each other; same for all fractal feet, except for depths 0 and 1). %
The performance of the grid feet initially increases with number of holes but plateaus between the 4x4 and 8x8 feet (significant differences between 3x3 and 4x4 but not between 2x2 and 3x3 or 4x4 and 8x8). %
The zig-zag feet show improvement with a decrease in ribbon width, which also causes an increase in the length of the gaps in between the ribbons (significant difference between ribbon widths 25 and 15, but not 25 and 20). %
The slit feet initially show improvement with a drop off after the slits become very narrow (gap size = 15 and 10 mm showing significant differences; no difference between 10 and 7; difference again between 7 and 5). %
The peak forces (magenta) have similar trends as jump height within a morphological family. %
All of these jumps took the same amount of power: Current draw had less than a 0.2\% difference in the mean between each condition and no statistically significant differences between any pairs of conditions for feet with the same surface area. %

\begin{figure}[ht!]
    \centering
    \includegraphics[width=\columnwidth]{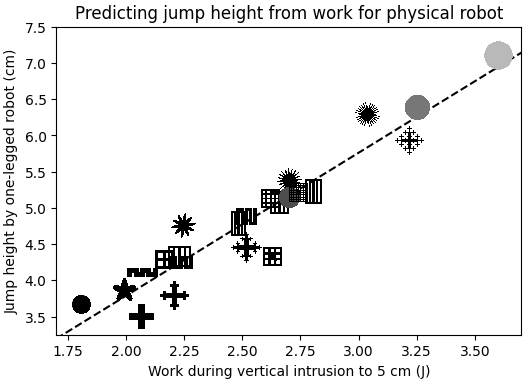}
    \caption{Average work during intrusion into physical glass beads to 5 cm predicts the robot's jump height on glass beads ($R^2 = 91\%)$. All black feet have the same surface area. }
    \label{fig:workjumpheights_physical}
\end{figure}

\begin{figure}[ht!]
    \centering
    \includegraphics[width=\columnwidth]{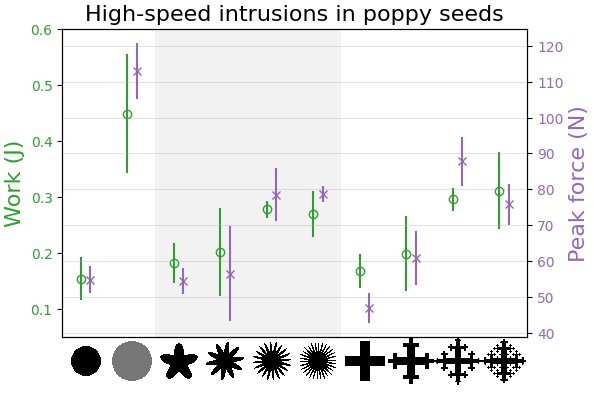}
    \caption{1.5 mm intrusions at 1.12 m/s into physical poppy seeds.}
    \label{fig:poppyseeds_physical}
\end{figure}

We compared the work done during fixed velocity intrusions at 0.00167 m/s on glass beads (one-way ANOVA, post-hoc Tukey) and found a similar pattern to the jump heights, except that the grid feet plateaued earlier (significant difference between 2x2 and 3x3, but not between 3x3, 4x4, and 8x8) and there was no significant difference between slit feet with gaps 15 and 10. %
All other comparisons which were significant for jump height were also significant for work. %
We compared the work done during an intrusion against the robot's jump height (Fig. \ref{fig:workjumpheights_physical}) and found a strong correlation, with height = $1.97 \cdot \text{work} - 0.16$, $R^2$ = $91\%$. %

Finally, we calculated the peak force and work in the 1.12 m/s poppy seed intrusions to 1.5 mm (Fig. \ref{fig:poppyseeds_physical}). %
Feet which did more work and which caused the robot to jump higher on glass beads were also associated with higher work and greater peak forces. %
There was a statistically significant difference between the peak forces exerted by the control round foot and the two higher-complexity fractal feet and feet with toes (one-way ANOVA, Tukey post-hoc test, p $<$ 0.01), between the work done by the control round foot and the fractal feet with depths 2 and 3 (one-way ANOVA, Tukey post-hoc test, p $<$ 0.05). 
This suggests that the pattern of higher complexity feet exerting more force on granular media scales across grain size and characteristics. %

\section{Methods for simulations}

Our physical experiments showed that foot shape affects forces and jump height, but cannot explain why this phenomenon occurs. %
We used a series of simulated vertical intrusions to investigate at the level of grain-grain interactions. %

\subsection{Simulated granular media beds}
\label{sec:methods_simulation_media}

We used LIGGGHTS \cite{kloss2012models} (LAMMPS Improved for General Granular and Granular Heat Transfer Simulations; LAMMPS stands for Large-scale Atomic/Molecular Massively Parallel Simulator), an open-source discrete element modeling system for granular media applications, to simulate vertical intrusions into poppy seeds and glass beads. %

\subsubsection{Simulated granular media bed generation}

Because LIGGGHTS can save and restart simulations, we were able to generate our poppy seed and glass bead beds each one time and then perform all of our simulation experiments in the same two beds to reduce variability across conditions. %
Granular media beds were generated by creating a bounding box with a length and width of 20 cm (poppy seeds) or 28 cm (glass beads) and dropping in particles from a height of 12 cm to 30 cm for 1 second (poppy seeds: 200,000 timesteps; glass beads: 1,000,000 timesteps). %
We allowed the bed to settle for 1 second, by which point it reached a stable kinetic energy of $2.541e^{-8}$ joules. %
Grains continue to move after pouring and the media must come to rest before testing. %
We then removed particles above 15 cm from the bottom of the bounding box. %
This removes the hump caused by pouring the grains, creating a flat surface. %
The intrusion was limited to 10 cm out of the total 15 cm height because the forces on an intruding object increased after 10 cm, suggesting interference from the bottom of the box. %

When simulations are saved and restarted, parameters --- including characteristics of the particles --- can be changed. %
Beds with different packing fractions can be generated by tuning the friction of the particles during the initial drop and settle time. %
The ``packing fraction'' of a granular media describes how much of the volume is filled by the grains, with a higher packing fraction corresponding to a more densely packed granular media. %
Once our bed was generated, we saved its packing fraction $\phi$ as metadata using the formula $\phi = (\frac{4}{3} a \pi r^3)((x_{max}-x_{min}) (y_{max}-y_{min}) z_{max})^{-1}$ 
%
%
where $a$ is the number of particles, $r$ is the radius of the particles, and the $x$, $y$, and $z$ values are the maximum and minimum coordinates of the particle bed. %
The poppy seed bed we generated had a packing fraction of 0.6036 and the glass bead bed had a packing fraction of 0.6115. %
The poppy seeds and glass beads used the parameters listed in Table \ref{tab:simulated_granular_media}. %
The poppy seed parameters are a standard model representing fresh poppy seeds (e.g., \cite{pravin2021effect}). %
The glass bead parameters are from a study of physical glass bead properties \cite{Tang2019}.

\begin{table}[h!]
    \centering
    \vspace{5mm}
    \caption{Parameters of simulated granular media }
    \label{tab:simulated_granular_media}
    \begin{tabular}{r|l|l}
        Parameter & Poppy seeds & Glass beads\\\hline\hline
        Particle density, $\rho$ & 1100 & 2500\\\hline
        Particle radius, $r$ & 1mm & 1.7mm\\\hline
        Young's modulus, $E$ & 5.e6 & 4.62e10\\\hline
        Poisson's ratio, $v$ & 0.3 & 0.24\\\hline
        Coefficient of restitution, $e$ & 0.2 & 0.926 \\\hline
        Coefficient of friction, $\mu$ & 0.5 & 0.16
    \end{tabular}
\end{table}

\subsection{Foot designs used in simulation}

\begin{figure}
    \includegraphics[width=\columnwidth]{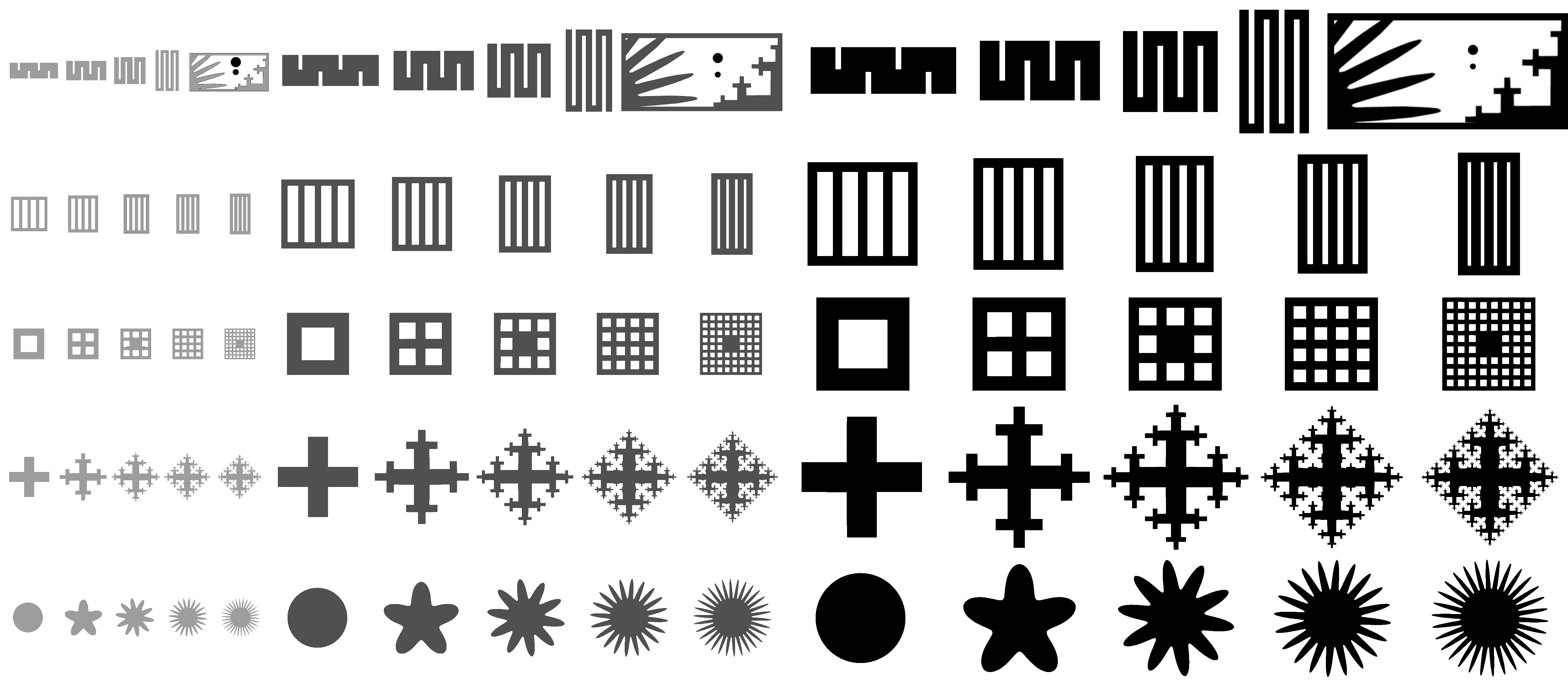}
    \caption{Experimental feet tested in simulation. All feet with the same color have the same surface area. The insets in the upper right-hand corner of each set indicate the relative size of a poppy seed and a glass bead. }
    \label{fig:feet_simulation}
\end{figure}

We simulated intrusions with all foot shapes tested in the physical experiments, and extended some families to include feet which would be difficult to test on the robot because the middle sections were either absent or too narrow for the ankle attachment (Fig. \ref{fig:feet_simulation}). %

\subsection{Simulated vertical intrusions}
\label{sec:methods_simulation_vertical_intrusions}

We simulated vertical intrusions to 10 cm at 0.2 and 1 m/s in both glass beads and poppy seeds. %
Because poppy seeds and glass beads vary greatly in stiffness, we used different timesteps for the two sets of simulations. %
For poppy seeds, we used timestep 5e-6s, and for glass beads, we used timestep 5e-7s, calculated to satisfy both Rayleigh time \cite{Li2005sandpiles} \cite{kloss2012models} and Hertzian Contact Duration \cite{Johnson1985}. The Rayleigh calculation gives 2.14e-6 s for the glass bead bed giving a fraction of 0.234 $t_R$, and gives 1.224e-4 s for the poppy seed bed with a fraction of 0.041 $t_R$. The Hertzian Contact Duration at the fastest 1 m/s speed gives 1.20e-5 s for the glass bed and 2.693e-4 s for the poppy seed bed with 24 and 54 steps per contact respectively. 

\begin{figure*}[ht!]
    \centering
    \vspace{3mm}
    \includegraphics[width=\textwidth]{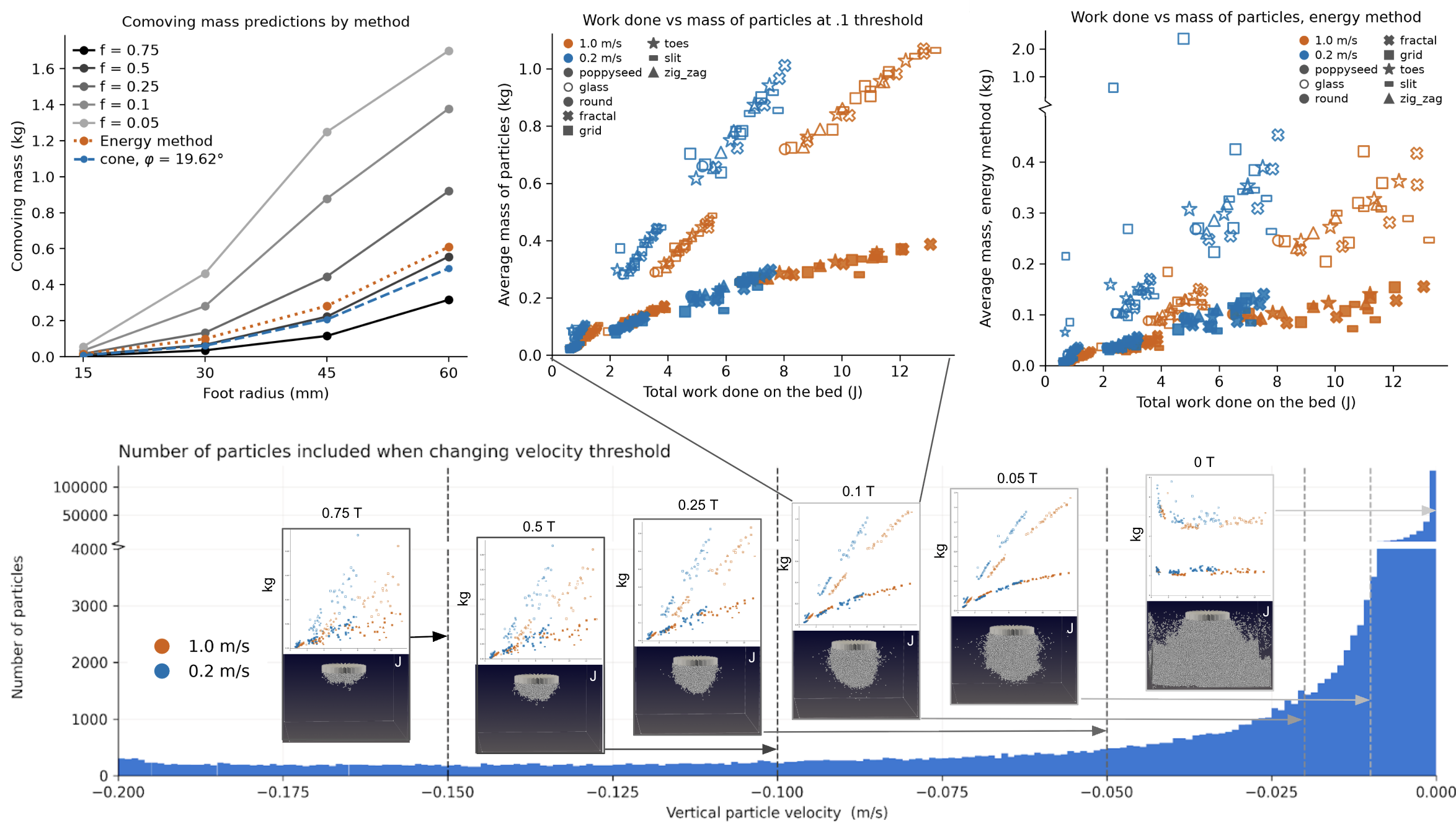}
    \caption{(Top left) Comparison of three methods of finding the co-moving mass under an intruding disc in simulated granular media: The cone predicted by a bulk-behavior model \cite{kang2018archimedes}, an energy-based method, and a velocity threshold. (Bottom) A visualization of the grains moving with the foot at a range of velocity thresholds. (Top middle) Work and average co-moving mass during intrusion to 10 cm using a 0.1 velocity threshold. (Top right) Work and co-moving mass during intrusion to 10 cm calculated using the energy method. }
    \label{fig:simulated_intrusions}
\end{figure*}

\section{Results from simulations}
\label{sec:comovingmass}

An object intruding into granular media recruits grains underneath it which move at a similar velocity, forming a cone-shaped ``stagnant'' zone. %
The shape of this cone directly relates to the forces exerted by the media in response to intrusion \cite{iikawa2025applicability, feng2019support, kang2018archimedes, aguilar2016robophysical}. %
Bulk-behavior models can describe the shape of the stagnant zone for simple, convex shapes \cite{kang2018archimedes}, but no such models exist for our complex foot shpaes. %
We used two methods to estimate the mass of grains moving with an intruding foot, and benchmarked against a state-of-the-art bulk behavior model \cite{kang2018archimedes} (Fig. \ref{fig:simulated_intrusions}). %

The first method uses velocity thresholding. %
A particle is included if $V_p \geq TV_f $ where $V_p$ is the particle's velocity, $T$ is the thresholding value, and $V_f$ is the velocity of the foot. %
We sum the mass of all included particles and report the average sum at each timestep over the whole 10 cm intrusion. %

The second method calculates the kinetic energy of the particles moving with the foot, with kinetic energy $KE = \sum_{i \in C} \left( \tfrac{1}{2}\, m_i \lvert \mathbf{v}_i \rvert^{2} + \tfrac{1}{2}\, I_i \lvert \boldsymbol{\omega}_i \rvert^{2} \right)$, and $I_i = \tfrac{2}{5}\, m_i r_i^{2}$. %
We calculate kinetic energy for every particle in the co-moving mass (membership determined by a 0.05 velocity threshold) and then calculate the additional mass the foot would need in order to have kinetic energy equal to $KE_{foot} + KE_{grains}$. %
Grains which move more therefore contribute more. 

We benchmarked the co-moving mass on the control feet against a bulk behavior model which uses the media's angle of repose \cite{kang2018archimedes}. %
We solved $F_z = K_\phi p_s g V$ for $K_\phi$ after determining the slope of $F_z$ from a linear fit on the glass bead 0.2 m/s intrusions, as these were the only intrusions satisfying the hydrostatic assumption, obtaining $\phi = 19.62^\circ$. %

The benchmarked mass agreed well with the kinetic energy method for the round control feet, and with a velocity threshold of $T = 0.5$ (Fig. \ref{fig:simulated_intrusions}, top left). %
Calculating the co-moving mass for all of the feet tested (Fig. \ref{fig:feet_simulation}) using a range of velocity thresholds (Fig. \ref{fig:simulated_intrusions}, bottom) and the kinetic energy method (Fig. \ref{fig:simulated_intrusions}, top right), we saw the same trend of a strong positive relationship between work and the mass of the grains moving with the foot. %
Interestingly, at velocity threshold 0.05-0.1, the relationship between work and mass became much less variable (Fig. \ref{fig:simulated_intrusions}, bottom and top middle). %


\section{Estimating performance from a foot outline}

We used the insight that the work a foot does on the media is related to the co-moving mass of grains under the foot (Sec \ref{sec:comovingmass}) to estimate the performance of a foot on granular media using only a 2D outline of the foot and the particle diameter. %
Our method is consistent across both poppy seeds and glass beads, which differ in size (2 mm vs 3.4 mm diameter) and characteristics (density, friction, etc.), and is consistent for both our simulated and physical data. %

\subsubsection{Estimating effective area from work}

We related work and surface area for our round control feet. %
In a low-speed intrusion, work scales linearly with surface area, but work scaled nonlinearly with surface area in our high-speed and low-density conditions (Fig. \ref{fig:calcEAworkandimg}, left). %
We estimated the area from the work done by a foot using a quadratic fit on the control round feet used in simulation and in the physical intrusions on glass beads (Fig. \ref{fig:calcEAworkandimg}, left), assuming no intercept. %
All fits had $R^2$ $>$ 99\%. %
We then calculated the effective area for each experimental foot --- the surface area that a foot with a simple shape would have to have in order to do the same work on the ground --- from the work done by each complex foot shape tested in simulation using these fits. %

\subsubsection{Estimating effective area from foot outlines}

\begin{figure}
    \centering
    \vspace{3mm}
    \includegraphics[width=\linewidth]{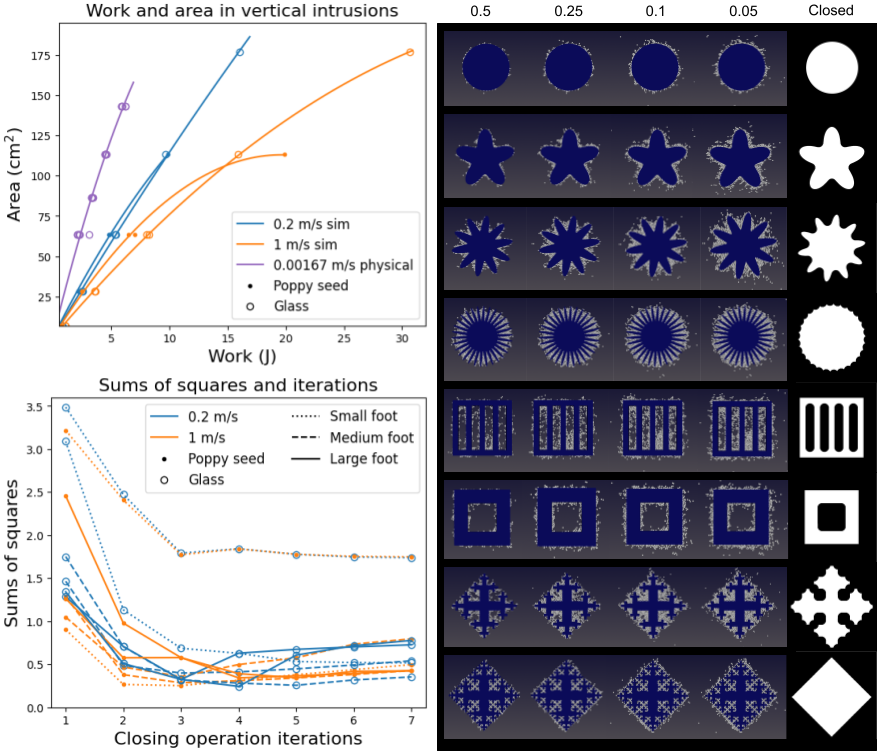}
    \caption{(Left, top) Prediction of area from work done on the ground by the control (round) feet. (Right) Examples of the shape of the top 5 mm layer of poppy seeds in a co-moving mass under the largest foot when viewed from above, calculated using a range of velocity thresholds and compared with images of the same feet closed at 4 poppy seed iterations. (Left, bottom) Sums of squared differences between effective areas calculated using image analysis and work done over 10 cm of vertical intrusion, as the number of dilations and erosions is increased. }
    \label{fig:calcEAworkandimg}
\end{figure}

Examining the grains in the top 5 mm of the co-moving mass (Fig. \ref{fig:calcEAworkandimg}), we see that across all velocity thresholds, there are grains in the hollow areas of the feet which had an increase in work and jump height relative to their surface area. %
More grains are moving with these feet than their surface area alone suggests. %

To estimate the effective area from the foot outline, we used two common image processing procedures from mathematical morphology: Dilation and erosion \cite{haralick1987image, li2026topology,lyu2026environment}. %
To perform these procedures, first define a structuring element $S$, for example a 3x3 square. %
For each pixel in the input image, overlay $S$. %
In a dilation, the output image takes value 1 at this location if any pixel overlapping with the structuring element $S$ has value 1. %
In erosion, the output image will take value 0 if any pixel overlapping with $S$ has value 0. %
Dilation followed by erosion is referred to as a closing operation because it ``closes'' holes in objects. %

We converted the foot images (all feet in Fig. \ref{fig:feet_simulation}) to a standardized 1000 x 1000 pixel format and defined round structuring elements with the diameters of one poppy seed and one glass bead. %
Ranging $n$ from 1 to 7, for each structuring element, we dilated each foot $n$ times and then eroded it $n$ times. %
This closing procedure created a similar shape to the top few layers of grains moving under the foot (Fig. \ref{fig:calcEAworkandimg}, right). %
We calculated the effective area from a closed image by summing the pixels with value 1. %

We compared the effective area predicted from the image to the effective area predicted from the work done by the foot in a simulated vertical intrusion using sums of squares (Fig. \ref{fig:calcEAworkandimg}, bottom left). %
In all combinations of foot size, particle, and velocity, the sums of squares begin to level off at about 3 iterations and in most cases the lowest value occurred at 4 iterations. %
The conditions with the highest overall sums of squares were the combinations with the lowest foot size-to-grain size ratio, suggesting that this procedure may be most predictive when there is a large difference between particle size and the surface area of an intruding foot. %
We used the 4-iteration closed images to generate effective area estimates. %

\subsubsection{Relationship between effective area estimations}

\begin{figure}
    \vspace{3mm}
    \includegraphics[width=\columnwidth]{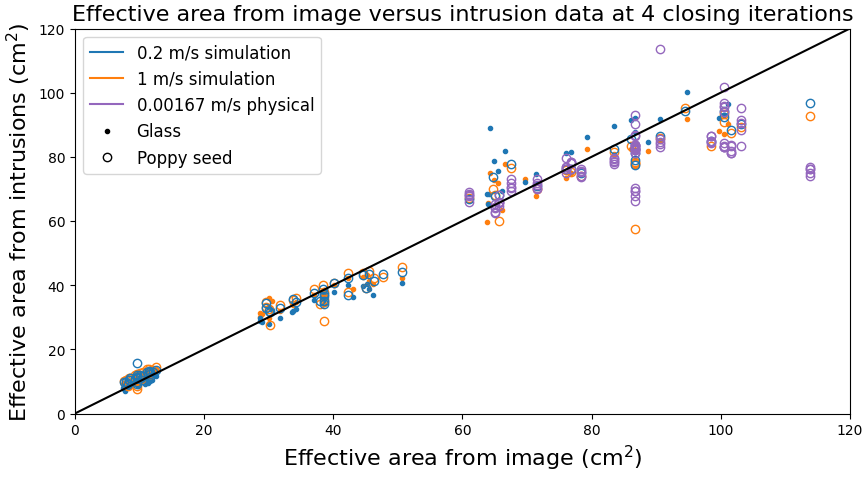}
    \caption{Image-based effective area plotted against work-based effective area at 4 closing iterations. The black line is the identity function.}
    \label{fig:EAimgvsEAwork}
\end{figure}

We plotted the effective area estimated from the images against the effective area estimated from the work done during vertical intrusion (Fig. \ref{fig:EAimgvsEAwork}), with an identity function line for comparison. %
The data tracks well against an identity line, with $R^2 = 93\%$, but some unexplained variance remains in the highest performing largest feet. %

\section{Discussion and conclusions}
\label{sec:conclusions}

Our physical jumping experiments and intrusions show that feet with complex shapes can elicit greater forces from granular media in response to intrusion than feet with equivalent surface areas but simple shapes. %
Our results complement previous research showing an increase in forces exerted on two parallel intruding objects compared with one intruding object of the same surface area as the two objects placed side by side \cite{pravin2021effect, agarwal2021efficacy}, with a peak in force production as the parallel objects approached each other followed by a drop as the objects get very close. %
Our simulated intrusions suggest this may be because a larger number of grains are recruited to move with a foot with a complex shape than a foot with an equivalent surface area, but a simple convex shape. %
There is a reduction in variability in the relationship between the co-moving mass and the work done on a simulated bed at a much more inclusive velocity threshold than that which we benchmarked with the bulk-behavior model and our kinetic energy method. %
It is not surprising that this would be the case for the high-velocity and small-particle conditions, but it is also true in the glass bead intrusions at 0.2 m/s, suggesting that the co-moving mass of grains which are not part of the well defined stagnant zone may be significantly contributing to the phenomenon of complex feet exerting more force. %

Our image-based analysis could be used as a design heuristic for roboticists working on applications in complex, unstructured environments. %
The procedure scales across particle sizes and grain characteristics, and requires only a particle diameter and foot outline. %
Roboticists who do not have access to granular media simulations or controlled granular media beds can still use this method to guide foot design, and check feet against a range of particle sizes. %

There are a few limitations to the conclusions that can be drawn from our research. %
First, we address only intrusion, but extraction may also play a role, and could explain the stronger trends in jumping performance with foot shape than in peak force (Fig. \ref{fig:physicaljumps}). %
Second, our image analysis can only be performed on flat intruders, but non-flat intruders change the shape of the stagnant zone \cite{iikawa2025applicability}. %
Finally, we build on work by \cite{kang2018archimedes} and others describing the shape of the stagnant zone of grains moving with an intruding object. %
Robotics research on locomotion in granular media would benefit from more detailed granular models which can account for the forces exerted on intruding objects which are concave or have holes. %

\section*{ACKNOWLEDGMENT}
We gratefully acknowledge NSF grants DBI-2334860 and IOS-1453106. Thank you to Caryn Canalia for administrative support. Thank you to Victoria Allman and Zachary Burman for assistance with equipment set-up and troubleshooting.


\bibliographystyle{ieeetr}

\bibliography{references}

\end{document}